\documentclass[letterpaper, 10 pt, conference]{ieeeconf}
\IEEEoverridecommandlockouts                               
\usepackage{breqn}
\usepackage{cuted}
\usepackage{xcolor}
\usepackage{capt-of}
\usepackage{amsfonts}
\usepackage{hyperref}
\usepackage{multirow}
\usepackage{mathtools}
\usepackage{dblfloatfix}
\usepackage{makecell}
\usepackage{amsmath}
\usepackage{amsfonts}
\usepackage{amssymb}
\usepackage{graphicx}
\usepackage{booktabs}

\usepackage[font=small, labelfont=bf]{caption}
\usepackage[ruled, lined, linesnumbered, commentsnumbered, longend, noend]{algorithm2e}

\usepackage{amssymb}

\usepackage{times}
\usepackage{microtype}
\makeatletter
\let\labelindent\relax
\makeatother
\usepackage{enumitem}

\newtheorem{reminder}{Reminder}

\usepackage{fancyhdr} 
\definecolor{pink}{RGB}{255, 192, 203}

\newcommand{\del}[1]{}

\usepackage[T1]{fontenc}      % font encoding
\usepackage[utf8]{inputenc}   % input encoding
\usepackage[vietnamese]{babel}

\def \paperName{HippoMapping}

\title{\LARGE \paperName: A Hippocampal-Inspired Cognitive Mapping} % Hippocampal

\author{
Duc Pham Minh$^{1}$ $\dagger$ \hspace{45pt}
Quang-Anh N.~D.$^{1}$ $\dagger$ \hspace{45pt}
Tuan Dang$^{1}$
\thanks{$\dagger$ Equal Contributions}
\thanks{$^{1}$Cognitive Robotics Lab, Department of Electrical Engineering and Computer Science, University of Arkansas, Fayetteville, AR 72701, USA. 
{\tt\small tuan.dang@uark.edu}}
}

\begin{document}

\maketitle 

\thispagestyle{empty}
\pagestyle{empty}

\begin{abstract}
% Autonomous navigation in novel environments poses challenges for traditional simultaneous localization and mapping (SLAM) systems, which often rely on auxiliary sensors, pre-trained models, or stable photometrics. Inspired by rodent hippocampal navigation, we introduce \paperName, a modular, training-free architecture that constructs topological cognitive maps using only monocular RGB input. By instantiating specialized sub-circuits-grid cells for path integration, head-direction cells for allocentric heading, boundary cells for geometric layout, and visual place cells for experience binding, the system achieves robust localization and loop closure without IMUs, GPS, or offline learning. Key innovations include: (i) tri-modal binding of visual, boundary, and heading snapshots for multi-sensory nodes; (ii) a live heading-confidence gate that adaptively fuses odometry and memory; (iii) dual visual-spatial novelty detection to prevent redundant or duplicate nodes; and (iv) centroid-preserving graph relaxation for symmetric drift correction. Evaluated in procedurally generated indoor scenes via AI2-THOR and real-world outdoor driving sequences (KITTI Odometry), \paperName~demonstrates stable mapping under appearance changes and sensor limitations. We will release our code publicly to support reproducibility and facilitate further research by the community.

Autonomous navigation in novel environments remains challenging for conventional SLAM systems, especially when vision is partially observed and appearance changes over time. Motivated by the hippocampal navigation system, we propose \paperName, a training-free architecture that builds topological cognitive maps from monocular RGB images. The system combines grid cells for path integration, head-direction cells for allocentric orientation, boundary cells for scene geometry, and visual place cells for associating observations with locations. Together, these components support localization and loop closure without IMUs, GPS, or offline training. \paperName~binds visual, boundary, and heading cues at each map node, adjusts the contribution of odometry and memory using heading confidence, and uses both visual and spatial novelty to decide when a new node should be created. A centroid-preserving graph relaxation step corrects accumulated drift while preserving the map structure. We evaluate the method in AI2-THOR environments and on real-world KITTI Odometry sequences. The results show that \paperName~can maintain stable topological maps under appearance changes and limited sensing. We plan to release the implementation publicly to support reproducibility.

% \cm{Don't forget to make video}

\end{abstract}

\section{Introduction}

Autonomous navigation requires solving two coupled problems:
\emph{localization} (where am I?) and \emph{place recognition}
(what have I seen before?). Classical visual SLAM systems~\cite{mur2015orb,campos2021orb} resolve this coupling geometrically, growing a map of landmarks and periodically minimizing reprojection error via bundle adjustment or pose-graph optimization. While highly accurate under controlled conditions, such systems depend on stable photometrics, handcrafted visual vocabularies for loop closure, and often auxiliary sensors such as IMUs for metric scale.
Learning-based place recognition~\cite{arandjelovic2016netvlad}
improves robustness to appearance change, but introduces a different dependency with large-scale offline training and domain transfer stability. When deployed in unseen indoor environments without privileged sensors or pretraining, both paradigms degrade gracefully only with difficulty.

Biological navigation offers a contrasting solution. Rodents construct stable spatial representations in novel, sensor-limited environments without prior maps or offline learning. The hippocampal formation decomposes spatial computation into specialized sub-circuits with grid cells that integrate velocity into metric phase codes, Head-Direction (HD) cells that stabilize allocentric heading through ring-attractor dynamics, boundary cells that encode geometric layout, and place cells that bind multimodal evidence into discrete experiences. Critically, these subsystems operate independently yet interact to
correct accumulated drift through memory-driven loop closure.

RatSLAM~\cite{milford2004ratslam,milford2008mapping} demonstrated that a biologically inspired continuous attractor network can produce topologically consistent maps from monocular input. However, it collapses the grid, HD, and place representations into a single pose-cell manifold. This architectural compression leads to three limitations: (1) no explicit measure of heading confidence to regulate odometry-memory fusion, (2) asymmetric loop-closure corrections that shift the map centroid, and (3) excitatory-only injection dynamics that allow transient multi-bump instabilities in the heading estimate.

\begin{figure}[t]
\centering
\includegraphics[width=0.95\columnwidth]{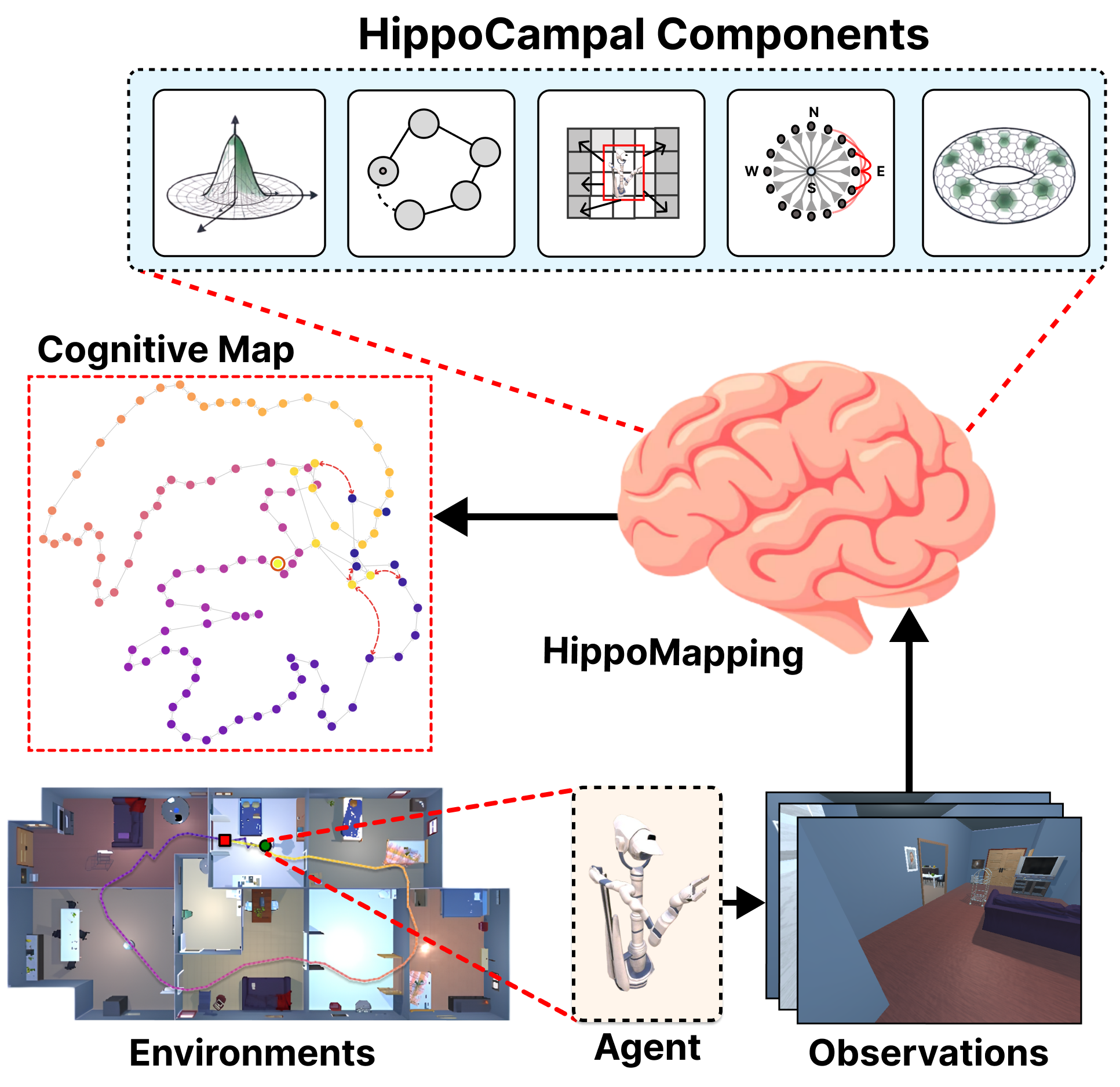}
\caption{Conceptual overview of \paperName. 
Monocular observations are processed by hippocampal-inspired modules (place cells, boundary cells, head-direction cells, and grid cells) to construct a topological cognitive map.
% \cm{Add description}
}
\label{fig:concept}
\end{figure}

Figure~\ref{fig:concept} illustrates the overall concept of the proposed \paperName~system, where visual observations are transformed into hippocampal-inspired spatial representations and integrated into a cognitive map during exploration.

\textbf{\paperName~}addresses these limitations through a modular,
training-free cognitive SLAM architecture. Each hippocampal sub-circuit is instantiated as an independent computational module and coupled only through well-defined interfaces. Operating from a single monocular RGB camera,
the system constructs a topological cognitive map of indoor environments without learned visual vocabularies, offline training data, IMU, GPS, LiDAR, or depth sensing. All parameters are analytically derived or biologically grounded.

The main contributions are:

\begin{enumerate}[label=(\roman*)]
  \item We demonstrate that decomposing a SLAM system into independent hippocampal sub-circuits yields measurably more stable maps in low-texture indoor environments than monolithic attractor formulations, without any learned components or auxiliary sensors.

  \item We introduce a heading-certainty signal derived from ring-attractor bump sharpness that continuously regulates the odometry-memory trade-off, removing the need for a hand-tuned fusion weight and providing the first explicit uncertainty estimate in a bio-inspired SLAM system.

  \item We prove that equal half-corrections in pose-graph relaxation preserve the map centroid across all iterations and show empirically that this eliminates the systematic centroid drift observed in asymmetric formulations, producing more consistent maps under loop closure.
\end{enumerate}

\section{Related work}

% Find 2-3 topics that are related to your work \\
% Example: \\
% Topic A: \\
% 1) Describe how your work is close to work [x,y,z]? \\
% 2) What difference between your work and this work? \\
% 3) How well does it perform over this work in general? \\
% Topic B: Same structure as topic A

\subsection{Classical and Learned Visual SLAM}
Classical visual SLAM systems primarily rely on geometric estimation for metric localization and mapping. ORB-SLAM~\cite{mur2015orb,campos2021orb} uses ORB features~\cite{rublee2011orb}, a covisibility graph, and bag-of-words place recognition~\cite{galvez2012bags}, while direct methods such as DSO~\cite{engel2018dso} optimize photometric consistency without explicit feature extraction. Recent systems increasingly incorporate learned representations, including SuperPoint~\cite{detone2018superpoint}, SuperGlue~\cite{sarlin2020superglue}, and DROID-SLAM~\cite{teed2021droid}. These methods provide strong metric localization, but differ from our training-free, topological setting in their reliance on metric estimation or learned visual representations.

% Classical and learned visual SLAM systems achieve strong metric localization via geometric feature pipelines and covisibility-graph optimization~\cite{mur2015orb,campos2021orb,mur2017orb2,rublee2011orb,galvez2012bags,engel2018dso}, or via learned feature detection and matching~\cite{detone2018superpoint,sarlin2020superglue,teed2021droid}. These methods differ from our training-free, topological setting in their reliance on metric estimation or learned visual representations.

\subsection{Visual Place Recognition and Topological Mapping}
Visual place recognition (VPR) is widely used for loop closure and topological localization, with recent methods addressing viewpoint and appearance variations for reliable place recognition~\cite{Gao2023LandmarkTDA}. Topological mapping represents environments as graphs of visited places \cite{pham2026t2nav} and their connectivity, avoiding the requirement for globally consistent metric coordinates. Recent systems such as 360ST-Mapping~\cite{360st_mapping}, PlaceNav~\cite{Suomela2023PlaceNavTNA}, and NavTopo~\cite{navtopo} explore visual and semantic cues for topological localization and navigation. These approaches mainly rely on learned visual or semantic representations, whereas \paperName~uses an explicit, training-free cognitive representation for topological mapping.

\subsection{Bio-Inspired and Hippocampal-Inspired Navigation}
% RatSLAM~\cite{milford2004ratslam,milford2008mapping} demonstrated vocabulary-free topological mapping using continuous attractor dynamics, while SeqSLAM~\cite{milford2012seqslam} improved visual place recognition through sequence matching. Individual hippocampal mechanisms have also been investigated for place-field navigation~\cite{arleo2000spatial}, head-direction stabilization~\cite{strosslin2005robust}, and visual place recognition~\cite{giovannangeli2006robust}. Continuous attractor models have provided computational models of grid-cell~\cite{burak2009accurate} and head-direction representations~\cite{skaggs1995model,zhang1996representation}, with recent work further exploring biologically inspired and neuromorphic navigation~\cite{Novo2024NeuromorphicPAA}.

RatSLAM~\cite{milford2004ratslam,milford2008mapping} demonstrated vocabulary-free topological mapping using continuous attractor dynamics, while NeuroSLAM~\cite{Yu2019NeuroSLAMAB} extended biologically inspired navigation by integrating neural representations of spatial location and head direction for visual SLAM. Individual hippocampal mechanisms have also been modeled for place-field navigation, head-direction stabilization, and visual place recognition~\cite{arleo2000spatial,strosslin2005robust}, alongside continuous attractor models of grid and head-direction cells~\cite{burak2009accurate,skaggs1995model,zhang1996representation} and recent neuromorphic navigation surveys~\cite{Novo2024NeuromorphicPAA}.

\subsection{Learning-Based and Foundation-Model Navigation}
Recent navigation systems increasingly exploit foundation models and large-scale learned representations for visual localization and navigation~\cite{Firoozi2023FoundationMIA,Zhou2023NavGPTERA}. ViNT~\cite{shah2023vint}, for example, demonstrates transferable visual navigation using a pretrained model. These approaches provide strong generalization but rely on pretrained representations and training data, in contrast to the training-free design of \paperName.

\section{System Overview}

\begin{figure*}[!t]
    \centering
    \includegraphics[width=0.99\linewidth]{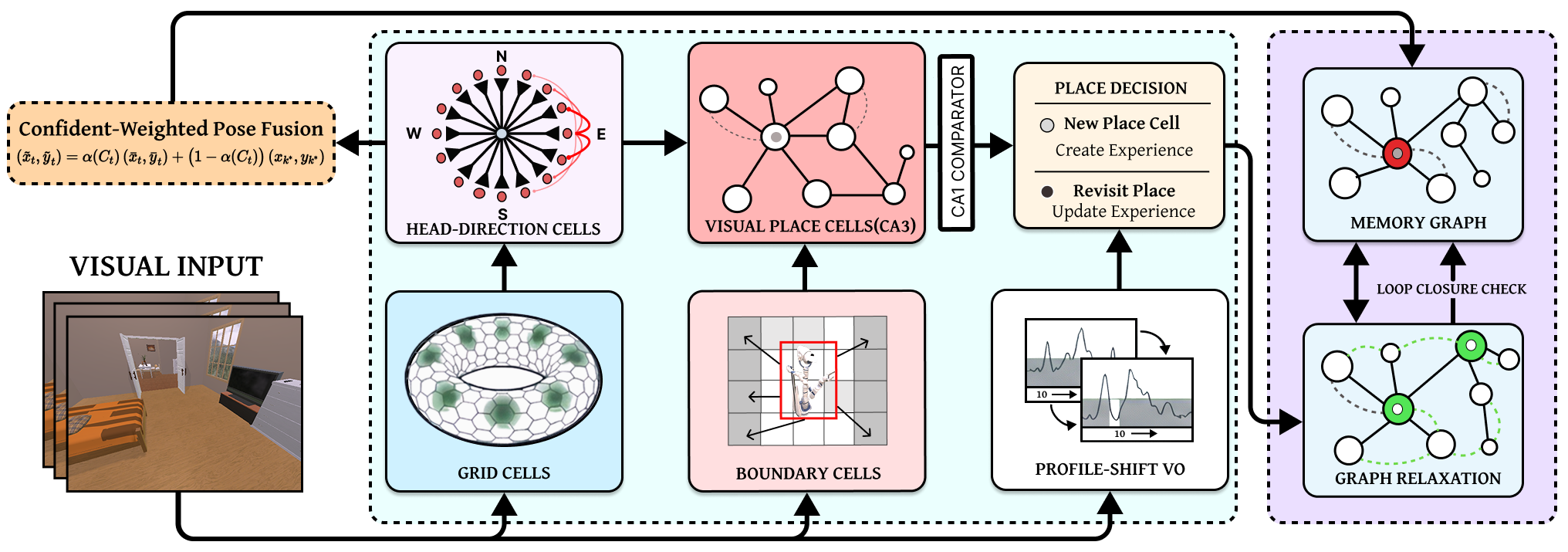}
    \caption{Architecture of \paperName. Monocular observations drive visual odometry and spatial modules. Place decisions create or revisit experiences, heading confidence controls position fusion, and verified loop closures trigger graph relaxation.
    }
    \label{fig:overall_architecture}
\end{figure*}

Figure~\ref{fig:overall_architecture} summarizes \paperName. Profile-shift visual odometry supplies motion estimates to grid and head-direction modules, while boundary and visual place cells encode scene context. A CA1-inspired comparator uses visual and spatial novelty to create or revisit experiences. The memory graph stores visual, boundary, and heading snapshots from the same camera stream, inspired by context-dependent spatial memory~\cite{epstein2017cognitive}. Heading confidence weights odometric and stored experience positions; verified loop closures trigger anchored graph relaxation and correction of the spatial modules. No offline training is required, although memories and local weights are updated online. Module equations and fixed implementation settings are provided in Sections~IV-C--IV-J and V-A, respectively.

\section{Methodology}
\subsection{Problem Formulation}
At each time step $t \in \{1,\dots,T\}$, the system receives a monocular RGB frame $\mathbf{I}_t \in \mathbb{R}^{H \times W \times 3}$ from a forward-facing camera. The allocentric pose and map are inferred solely from optic flow between consecutive frames, so drift must be corrected through the memory-based mapping system.

The system outputs three quantities. First, an allocentric pose estimate $\tilde{\mathbf{p}}_t = (\tilde{x}_t, \tilde{y}_t, \tilde{\theta}_t) \in \mathbb{R}^2 \times \mathbb{S}^1$. Second, a cognitive map $\mathcal{G}_t = (\mathcal{V}_t, \mathcal{E}_t)$ represented as a directed graph of spatial experiences and relative-motion edges. Third, a loop-closure indicator $\ell_t \in \{0,1\}$ and, when $\ell_t=1$, the corresponding graph-relaxation correction.

\begin{reminder}
In this work, no IMU, GPS, wheel-encoder odometry, depth camera, or LiDAR signal is available or used at any stage of the pipeline.
\end{reminder}

\subsection{Preliminaries} \label{sec:prelim}
Each experience node $v_k \in \mathcal{V}$ stores a tuple:
\begin{equation}
\begin{aligned}
v_k = \bigl(&
x_k,\; y_k,\; \theta_k, \mathbf{f}_k \in \mathbb{R}^{D_f}, 
\mathbf{d}_k \in \mathbb{R}^{N_{\mathrm{BC}}}, \\
& \mathbf{h}_k \in \mathbb{R}^{N_{\mathrm{HD}}}, F_k
\bigr)
\end{aligned}
\label{eq:node}
\end{equation}
where $\mathbf{f}_k$ is the visual descriptor at creation time, $\mathbf{d}_k$ the boundary-cell vector, $\mathbf{h}_k$ the head-direction activation snapshot, and $F_k$ a stored camera frame, sampled every 5 steps to bound memory usage. Each directed edge $e_{kl} \in \mathcal{E}$ carries $(\Delta x_{kl},\, \Delta y_{kl},\, \Delta\theta_{kl})$. Angles are always  normalized to $(-\pi, \pi]$, we write $\theta_1 \ominus \theta_2  = \mathrm{atan2}(\sin(\theta_1 {-} \theta_2),\;\cos(\theta_1 {-} \theta_2))$ for the signed angular difference.

\subsection{Module 1: Profile-Shift Visual Odometry} \label{sec:pi}

Path integration accumulates self-motion signals to estimate position without external landmarks~\cite{moser2008place}. Following the RatSLAM formulation~\cite{milford2004ratslam}, \paperName~ estimates motion using 1D horizontal intensity profile matching between consecutive grayscale frames. Each frame is divided into a \emph{horizon band} (top 40\%) and a \emph{ground band} (bottom 40\%) bands for rotation and translation estimation respectively, with motion estimated via minimum L1 circular profile shift.

\subsubsection{Rotation and translation estimates.}
Following RatSLAM~\cite{milford2004ratslam}, angular velocity is estimated from the minimum-L1 circular shift of the horizon-band profile, $\dot\theta^{\mathrm{PI}}_t = \hat{s}^{\mathrm{rot}}_t \cdot \alpha_\theta/W$ ($s_{\max}{=}140$, $\alpha_\theta{=}100^\circ$), and forward speed from the analogous ground-band residual, $v_t = \varepsilon^\star_t \cdot \lambda_v$ ($\lambda_v{=}0.1$).

% \subsubsection{Rotation estimate.}
% The best circular shift of the horizon-band profile minimises the L1 distance:
% \begin{equation}
%     \hat{s}^{\mathrm{rot}}_t
%     = \arg\min_{s \in [-s_{\max},\, s_{\max}]}
%       \frac{1}{W}
%       \sum_{j=1}^{W}
%       \bigl|\bar{\mathbf{r}}_{t-1}[\,j + s\,] - \bar{\mathbf{r}}_t[j]\bigr|,
%     \label{eq:rot_shift}
% \end{equation}
% with indices taken modulo $W$ and $s_{\max} = 140$.
% The angular velocity is calculates by $\dot\theta^{\mathrm{PI}}_t = \hat{s}^{\mathrm{rot}}_t \cdot \frac{\alpha_\theta}{W}, \alpha_\theta = 100 \cdot \frac{\pi}{180}\;\mathrm{rad}$.

% \subsubsection{Translation estimate.}
% The minimum L1 residual over ground-band shifts,
% \begin{equation}
%     \varepsilon^\star_t = \min_{s \in [-s_{\max},\,s_{\max}]}
%       \frac{1}{W}\sum_{j=1}^{W}
%       \bigl|\bar{\mathbf{p}}_{t-1}[j{+}s] - \bar{\mathbf{p}}_t[j]\bigr|,
%     \label{eq:trans_err}
% \end{equation}
% measures how much the scene has changed irrespective of lateral shift,
% and serves as a proxy for forward speed:
% $v_t = \varepsilon^\star_t \cdot \lambda_v$, $\lambda_v = 0.1$.

\subsubsection{Pose integration.}
The allocentric pose is propagated by the standard unicycle forward
model:
\begin{equation}
    \theta^{\mathrm{PI}}_t = \theta^{\mathrm{PI}}_{t-1} + \dot\theta^{\mathrm{PI}}_t,
    \quad
    \begin{pmatrix}x_t\\y_t\end{pmatrix}
    = \begin{pmatrix}x_{t-1}\\y_{t-1}\end{pmatrix}
    + v_t \begin{pmatrix}\cos\theta^{\mathrm{PI}}_t\\\sin\theta^{\mathrm{PI}}_t\end{pmatrix}.
    \label{eq:pose_int}
\end{equation}
Heading is re normalized to $(-\pi, \pi]$ after every step. The accumulated pose $(x_t, y_t, \theta^{\mathrm{PI}}_t)$ is the primary motion input to all downstream modules.

\subsection{Module 2: Visual Place Cells}
\label{sec:vpc}

Place cells fire when the animal occupies a specific location, driven by multi-sensory input from the entorhinal cortex~\cite{okeefe1978hippocampus,fernandez2022place}. \paperName~approximates this using a visual template library that associates descriptors with stored experiences.

\subsubsection{Visual descriptor.}
From each greyscale frame resized to $64 \times 48$, three features are extracted: column sums (horizontal profile $\mathbf{f}^h \in \mathbb{R}^{64}$), row sums (vertical profile $\mathbf{f}^v \in \mathbb{R}^{48}$), and a 16-bin Sobel gradient magnitude histogram $\mathbf{f}^e \in \mathbb{R}^{16}$. After zero-mean, unit-variance normalization, the components are concatenated and L2-normalized by $\mathbf{f}_t = \mathrm{L2Norm}\Bigl([\mathbf{f}^h_t;\mathbf{f}^v_t;\mathbf{f}^e_t]\Bigr)$ with $\mathbb{R}^{128}$.

\begin{figure*}[htbp]
\centering
\includegraphics[width=0.7\textwidth]{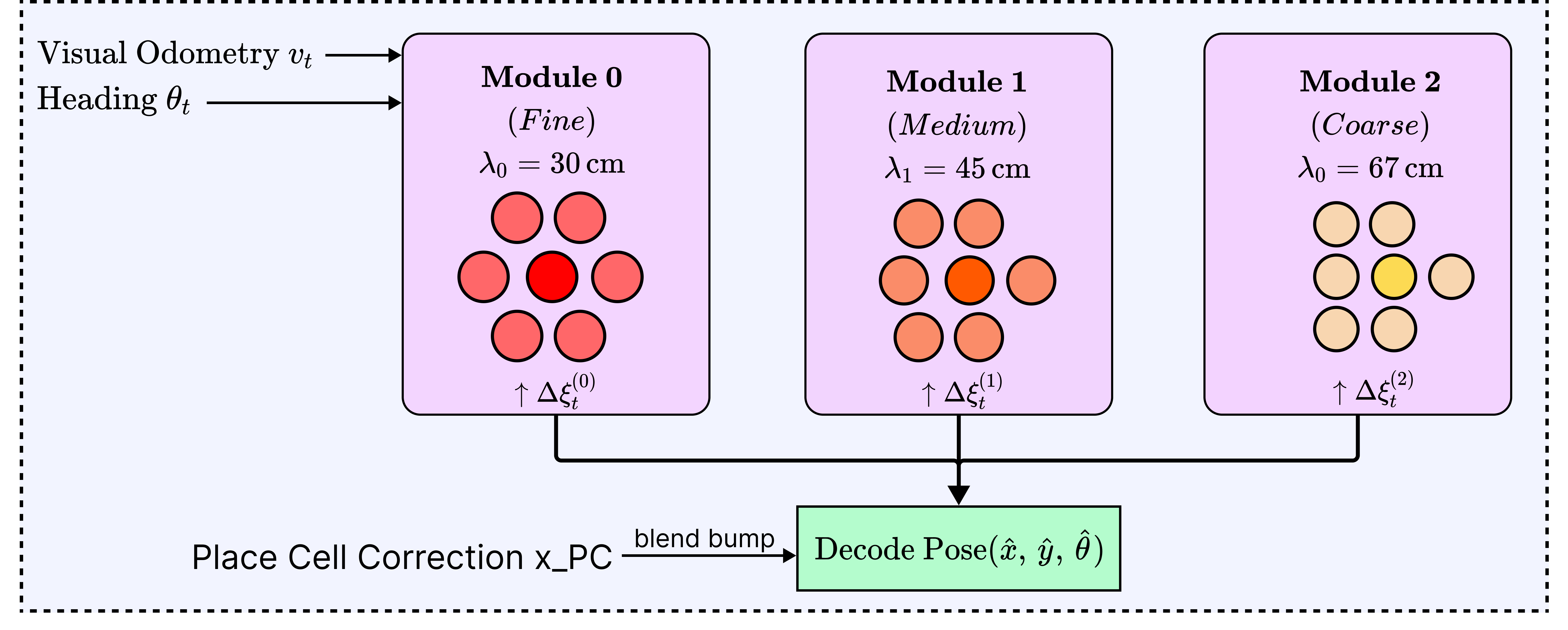}
\caption{Grid-cell CAN with nominal spacings of 30, 45, and 67\,cm. Each module maintains a toroidal activity bump; place-cell feedback $\mathbf{x}_{PC}$ corrects drift. Module 0 supplies the decoded position for fusion.}
\label{fig:grid_cell_can}
\end{figure*}

\subsubsection{Template matching and novelty.}
The descriptor is compared with stored templates $\mathbf{f}_k$ using cosine similarity
\begin{equation}
\phi_{tk} =
\frac{\mathbf{f}_t \cdot \mathbf{f}_k}
{\|\mathbf{f}_t\|_2 \|\mathbf{f}_k\|_2},
\qquad
k=1,\dots,|\mathcal{V}|.
\label{eq:similarity}
\end{equation}

The best match is $k^\star=\arg\max_k \phi_{tk}$ with score $\phi_t^\star$. If $\phi_t^\star \ge \tau_{\mathrm{vpc}} = 0.97$, the frame is assigned to experience $v_{k^\star}$ and its weight is updated via Oja learning. Otherwise the view is marked novel, subject to a minimum inter-creation interval of $\kappa_{\mathrm{new}}=3$ frames to suppress near-duplicate nodes during fast motion. The pair $(\phi_t^\star,\texttt{is\_new\_visual})$ is passed to the place-decision module in \S\ref{sec:decision}.

\subsection{Module 3: Grid Cells}
\label{sec:gc}

Grid cells in the medial entorhinal cortex form periodic spatial firing fields that support path integration through velocity-driven phase translation \cite{hafting2005microstructure,burak2009accurate}, \paperName~models this mechanism as a multi-module two-dimensional continuous attractor network (CAN) with toroidal topology.

\subsubsection{Network dynamics.}
Each module $k$ maintains an activity sheet
$\mathbf{A}^{(k)}_t \in \mathbb{R}^{N \times N}$ with periodic boundaries.
Recurrent connectivity follows a Mexican-hat kernel
\begin{equation}
W(r)=
A_{\mathrm{exc}}e^{-r^2/2\sigma_{\mathrm{exc}}^2}
-
A_{\mathrm{inh}}e^{-r^2/2\sigma_{\mathrm{inh}}^2},
\end{equation}
which stabilizes a single activity bump representing the current spatial phase.

\subsubsection{Velocity-driven update.}
Let $\mathbf{v}_t$ denote translational velocity from visual odometry and $\theta_t$ the allocentric heading. Velocity is rotated into world coordinates and converted to a phase displacement,
$\Delta \boldsymbol{\xi}^{(k)}_t = R(\theta_t)\mathbf{v}*t/\lambda_k$,
where $\lambda_k$ is the spatial scale of module $k$. Figure~\ref{fig:grid_cell_can} illustrates the three-module CAN with fine ($30$,cm), medium ($45$,cm), and coarse ($67$,cm) scales. Place-cell feedback $\mathbf{x}*{PC}$ corrects drift via bump blending, and the finest module provides the decoded pose $(\hat{x},\hat{y},\hat{\theta})$ for fusion.

\subsubsection{Multi-scale representation and correction.}
Spacings follow $\lambda_k=\lambda_0\gamma^k$. Place-cell feedback $\mathbf{x}_{PC}$ softly shifts activity toward the matched position's phase, correcting drift after loop closure (\S\ref{sec:lc}). The finest module supplies $(\hat{x}^{\mathrm{gc}}_t,\hat{y}^{\mathrm{gc}}_t)$ for pose fusion in Eq.~\ref{eq:gc_blend}.

\subsection{Module 4: Boundary Cells} \label{sec:bc}
Boundary vector cells fire when an environmental boundary lies at a preferred allocentric distance and direction from the animal \cite{okeefe1996geometric,barry2006experience,solstad2008representation}. \paperName~approximates this mechanism using a lightweight ray-casting scheme over the Sobel edge map of the current frame.

\subsubsection{Edge map and ray casting.}
The frame is converted to greyscale and Sobel filtered, with gradient magnitude thresholded at $\tau_e=40$ to produce a binary edge map $\mathbf{E}_t$.  
From the image centre $(c_x,c_y)$, $N_{\mathrm{rays}}=32$ rays are cast at uniformly spaced angles $\phi_n$. Each ray advances until it hits an edge or the image boundary:
\begin{equation}
d_n = \min \{r \in \mathbb{Z}^+ : \mathbf{E}_t(c_x+r\cos\phi_n,c_y+r\sin\phi_n)>0\}.
\end{equation}

\subsubsection{Population encoding.}
% Distances $d_n$ and edge strengths $\sigma_n$ are rotated into allocentric coordinates using the current HD heading ($\S$\ref{sec:hd}). A boundary-vector population code over preferred distance–direction pairs is then computed:
% \begin{equation}
% A[d_i,\phi_j] =
% \sum_n \sigma_n
% G(d_n-d_i;\sigma_d)
% G_{\mathrm{circ}}(\phi_n^{\mathrm{alloc}}-\phi_j;\sigma_\phi).
% \end{equation}

Distances $d_n$ and edge strengths are rotated into allocentric coordinates using the current HD heading ($\S$\ref{sec:hd}) and accumulated into a boundary-vector population code over preferred distance-direction pairs, following the BVC formulation of~\cite{barry2006experience}.

The flattened activation vector $\mathbf{d}_k$ forms the boundary component stored in each experience node. Temporal smoothing is applied using an IIR filter ($\alpha_b=0.6$), and the strongest boundary cue $(d^\star,\phi^\star)$ is passed to the head-direction module as a geometric anchor.

\subsection{Module 5: Head-Direction Cells with Mexican-Hat Ring Attractor}
\label{sec:hd}

Head-direction (HD) cells maintain an allocentric heading representation through a ring-attractor circuit with Mexican-hat connectivity, where neurons with similar preferred directions excite each other while distant neurons inhibit each other~\cite{taube1990head,skaggs1995model,zhang1996representation}. This interaction stabilizes a single activity bump and suppresses spurious multi-peak states. \paperName~implements this circuit using $N_{\mathrm{HD}} = 60$ neurons uniformly distributed over $[0,2\pi)$.

\subsubsection{Mexican-hat connectivity and external drive}
Following the Mexican-hat ring-attractor formulation of~\cite{skaggs1995model,zhang1996representation}, recurrent connectivity provides local excitation and global inhibition, $W_{ij}=A_{\mathrm{exc}}\cos(\theta^i-\theta^j)-A_{\mathrm{inh}}$, and angular-head-velocity input $\mathbf{I}^{\mathrm{AHV}}_t$ shifts the bump proportionally to $\omega_t$~\cite{skaggs1995model}. Path-integration heading $\theta^{\mathrm{PI}}_t$ and the nearest boundary angle $\phi^\star$ each inject a Gaussian bump into the population (widths $\sigma_{\mathrm{HD}}=\pi/N_{\mathrm{HD}}$, gain $\gamma_b=0.3$), blended at rate $\eta_{\mathrm{ext}}=0.1$.

% \subsubsection{Mexican-hat connectivity}

% The recurrent weight between neurons $i$ and $j$ is
% \begin{equation}
%     W_{ij} = A_{\mathrm{exc}}\cos(\theta^i - \theta^j) - A_{\mathrm{inh}},
% \end{equation}
% where the cosine term provides local excitation and the constant term enforces global inhibition. The matrix $\mathbf{W}\in\mathbb{R}^{N\times N}$ is precomputed and reused at each time step.

\begin{figure}[htbp]
\centering
\includegraphics[width=0.7\columnwidth]{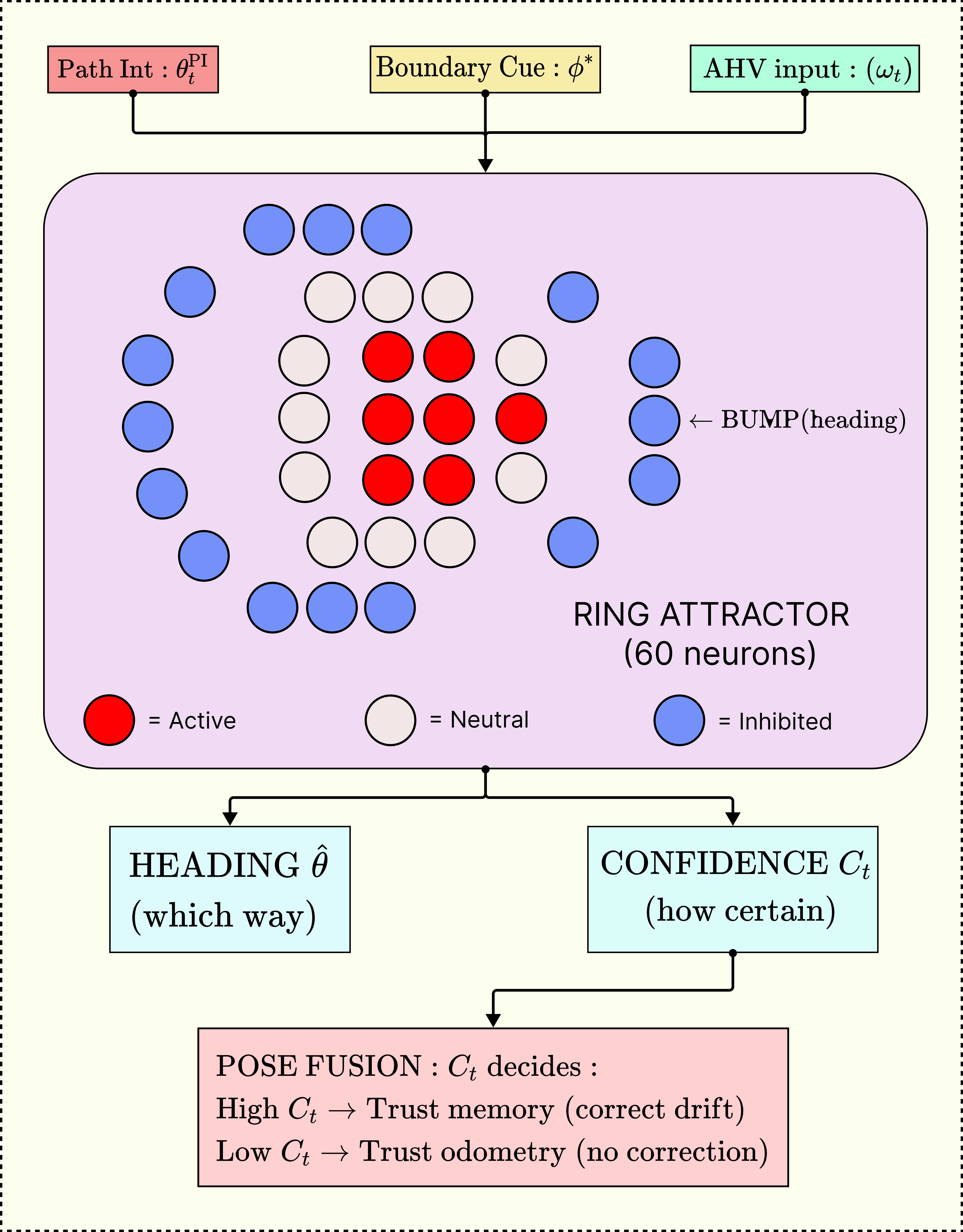}
\caption{Head-direction cells ring attractor. Three inputs drive the ring: path integration $\theta_t^{\mathrm{PI}}$, boundary cue $\phi^*$, and angular-head-velocity $\omega_t$. The bump (red cluster) encodes the current heading, while its sharpness determines confidence $C_t$. In pose fusion, $C_t$ controls the trade-off between memory-based correction and raw odometry.}
\label{fig:hd_ring}
\end{figure}

Figure~\ref{fig:hd_ring} illustrates the ring attractor: 60 neurons with Mexican-hat connectivity maintain a bump encoding heading. Three inputs drive the system: path integration $\theta_t^{\mathrm{PI}}$, boundary cue $\phi^*$, and angular velocity $\omega_t$. The bump's sharpness yields confidence $C_t$ (Eq.~\ref{eq:hd_conf}), which adaptively weights memory vs. odometry in pose fusion ($\S$\ref{sec:graph}).

% \subsubsection{External input}

% Path-integration heading $\theta^{\mathrm{PI}}_t$ injects a Gaussian bump scaled by confidence $\kappa_{\mathrm{PI}}$:

% \begin{equation}
% \mathbf{a}^{\mathrm{ext}}_t =
% \kappa_{\mathrm{PI}}
% \exp\!\left(
% -\frac{(\theta^{\mathrm{PI}}_t - \boldsymbol\theta)^2}
% {2\sigma_{\mathrm{HD}}^2}
% \right),
% \label{eq:hd_ext_pi}
% \end{equation}
% with preferred direction vector $\boldsymbol\theta$ and tuning width $\sigma_{\mathrm{HD}}=\pi/N_{\mathrm{HD}}$. Activations are blended with rate $\eta_{\mathrm{ext}}$ by $\mathbf{a}_t \leftarrow (1-\eta_{\mathrm{ext}})\mathbf{a}_{t-1} + \eta_{\mathrm{ext}}\mathbf{a}^{\mathrm{ext}}_t$. Boundary Cells provide an additional directional cue via a narrower Gaussian bump centered at the nearest boundary angle $\phi^\star$ with gain $\gamma_b$ and strength $\sigma_{\max}$:

% \begin{equation}
% \mathbf{a}_t \leftarrow
% \mathbf{a}_t +
% \gamma_b \eta_{\mathrm{ext}}\sigma_{\max}
% \exp\!\left(
% -\frac{(\phi^\star-\boldsymbol\theta)^2}{\sigma_{\mathrm{HD}}^2/2}
% \right).
% \label{eq:hd_bc_update}
% \end{equation}

% \subsubsection{AHV input}
% Angular-head-velocity (AHV) cells shift the activity bump according to angular velocity $\omega_t$~\cite{skaggs1995model}:
% \begin{equation}
% \mathbf{I}^{\mathrm{AHV}}_t =
% \omega_t\bigl[
% \cos(\boldsymbol\theta-\hat\theta_{t-1}-\delta) -
% \cos(\boldsymbol\theta-\hat\theta_{t-1}+\delta)
% \bigr],
% \label{eq:ahv}
% \end{equation}
% where $\hat\theta_{t-1}$ is the previously decoded heading and $\delta$ is the AHV phase offset.

\subsubsection{Recurrent dynamics}

After external and AHV inputs, one Euler step of the ring-attractor dynamics sharpens the bump by $\mathbf{a}_t \leftarrow \bigl[\mathbf{a}_t + \eta_{\mathrm{rec}}(\mathbf{W}\mathbf{a}_t + \mathbf{I}^{\mathrm{AHV}}_t) \bigr]_+$. The activity vector is then $\ell^1$-normalized to maintain constant mean firing rate by Eq. \ref{eq:hd_norm}.

\begin{equation}
\mathbf{a}_t \leftarrow
\frac{r_0 N_{\mathrm{HD}}}{\|\mathbf{a}_t\|_1}\mathbf{a}_t .
\label{eq:hd_norm}
\end{equation}

\subsubsection{Heading decoding}

The estimated heading is obtained from the circular mean of normalized activations:
\begin{equation}
\hat\theta^{\mathrm{HD}}_t =
\mathrm{atan2}\!\left(
\sum_i \bar{a}^i \sin\theta^i,
\sum_i \bar{a}^i \cos\theta^i
\right),
\label{eq:hd_decode}
\end{equation}
where $\bar{a}^i = a^i/\|\mathbf{a}_t\|_1$. The mean resultant length
\begin{equation}
C_t =
\sqrt{
\left(\sum_i \bar{a}^i \sin\theta^i\right)^2 +
\left(\sum_i \bar{a}^i \cos\theta^i\right)^2
}
\in [0,1]
\label{eq:hd_conf}
\end{equation}
measures bump sharpness and serves as a confidence signal used for pose fusion in \S\ref{sec:graph}.

\subsection{Place Cell Decision and Experience Creation} \label{sec:decision}
A new experience $v_{\mathrm{new}}$ is created at time $t$ when one of three conditions holds: C1 (\textit{visual novelty}): $\phi^\star_t < \tau_s$;  
C2 (\textit{spatial novelty}): the nearest node is farther than $\tau_d$, $\rho_t > \tau_d$; C3 (\textit{moderate novelty}): the visual match is acceptable ($\phi^\star_t \geq \tau_s^-$) but the spatial distance exceeds the merge threshold ($\rho_t > \tau_m$).
\begin{equation}
\nu_t = \mathbf{1}\!\left[
\phi^\star_t < \tau_s
\;\vee\;
\rho_t > \tau_d
\;\vee\;
(\phi^\star_t \geq \tau_s^- \wedge \rho_t > \tau_m)
\right],
\label{eq:place_decision}
\end{equation}
where $\rho_t = \min_k \| \mathbf{p}_t - \mathbf{p}_k \|_2$ is the distance to the nearest node and $\nu_t = 1$ triggers creation. Otherwise, the frame is assigned to the nearest experience $v_{k^\star}$.

The combined visual and spatial criteria avoid two failure modes: purely visual gating creates duplicate nodes under appearance change, while purely spatial gating creates redundant nodes in visually uniform regions. On revisit, only the heading $\theta_{k^\star}$ is updated, the stored position $(x_{k^\star},y_{k^\star})$ remains fixed to preserve spatial separation between experiences.

\subsection{Memory Graph and Pose Fusion} \label{sec:graph}
\subsubsection{Edge creation.}
A directed edge is inserted between the previous and current
experience whenever the experiences differ and the per-frame
displacement is non-trivial ($|\Delta \mathbf{p}| > 10^{-6}$\,m):
\begin{equation}
    e_{kl} \leftarrow
    \bigl(
      x_t - x_{t-1},\;
      y_t - y_{t-1},\;
      \theta_t \ominus \theta_{t-1}
    \bigr).
    \label{eq:edge_create}
\end{equation}

\subsubsection{Confidence-weighted pose fusion.}
The fused position blends three sources: the raw PI estimate $(x_t, y_t)$, the grid-cell CAN decoded position $(\hat x_t^{\mathrm{gc}}, \hat y_t^{\mathrm{gc}})$, and the stored experience position $(x_{k^\star}, y_{k^\star})$. First, the PI and grid-cell estimates are combined in proportion to grid-cell bump confidence $c_t^{\mathrm{gc}}$:
\begin{equation}
    \begin{pmatrix}\bar x_t\\\bar y_t\end{pmatrix}
    =
    (1 - \beta_{\mathrm{gc}})
    \begin{pmatrix}x_t\\y_t\end{pmatrix}
    +
    \beta_{\mathrm{gc}}
    \begin{pmatrix}\hat x_t^{\mathrm{gc}}\\\hat y_t^{\mathrm{gc}}\end{pmatrix}.
    \label{eq:gc_blend}
\end{equation}
with $\beta_{\mathrm{gc}} = \min(c_t^{\mathrm{gc}},\; 0.5)$ The blended odometric estimate is then fused with the stored experience position, with the blend coefficient governed by HD confidence $C_t$ (Eq.~\ref{eq:hd_conf}):
\begin{equation}
    \begin{pmatrix}\tilde x_t\\\tilde y_t\end{pmatrix}
    =
    \alpha(C_t)
    \begin{pmatrix}\bar x_t\\\bar y_t\end{pmatrix}
    +
    (1 - \alpha(C_t))
    \begin{pmatrix}x_{k^\star}\\y_{k^\star}\end{pmatrix},
    \label{eq:pose_fuse}
\end{equation}
where $\alpha(C_t) = \alpha_0 \max(0.3,\; 1 - C_t), \alpha_0 = 0.65$. When $C_t \to 1$ (sharp bump, confident heading), $\alpha(C_t) \to 0.195$, so the retrieved experience position dominates and continuously absorbs odometric drift. When $C_t \to 0$ (diffuse activity, disoriented agent), $\alpha(C_t) \to 0.65$, so the raw odometric estimate dominates and prevents overcorrection in unmapped territory. This adaptive weighting is the primary mechanism by which the absence of GPS and IMU is compensated, the more certain the heading by the HD population, the more it trusts its episodic memory of where that heading should place it.

\subsection{Loop Closure and Anchored Graph Relaxation} \label{sec:lc}
\subsubsection{Candidate selection.}

Loop closure is considered when $|\mathcal{V}| \geq 4$ and $t > 20$. 
A node $v_k$ is selected as a candidate if: (i) $k \neq k^\star$ and it is not an immediate neighbor of the current node, (ii) it was created at least 15 frames earlier, (iii) $\|(x_k,y_k)-(\tilde x_t,\tilde y_t)\|_2 \geq 0.05$\,m, and (iv) a reference frame $F_k$ is available. The spatial constraint avoids trivial matches between adjacent nodes.

\subsubsection{ORB-RANSAC geometric verification.}

% Each candidate frame $F_k$ is matched with $\mathbf{I}_t$ using ORB features~\cite{rublee2011orb} and brute-force Hamming matching. The 50 best matches are used to estimate a homography via RANSAC. The match score is
% $\rho_k = 0.7 \cdot |\mathcal{M}_{\mathrm{inlier}}| / 50 + 0.3 \cdot \exp(-\bar d_{\mathrm{ORB}} / 50)$, where $|\mathcal{M}_{\mathrm{inlier}}|$ is the RANSAC inlier count and $\bar d_{\mathrm{ORB}}$ is the mean Hamming distance. A candidate is accepted if $\rho_k \geq \tau_{\mathrm{LC}} = 0.75$.

Each candidate frame $F_k$ is matched with $\mathbf{I}_t$ using standard ORB feature matching and RANSAC homography estimation~\cite{rublee2011orb}. The match score combines inlier ratio and mean descriptor distance, $\rho_k = 0.7 \cdot |\mathcal{M}_{\mathrm{inlier}}| / 50 + 0.3 \cdot \exp(-\bar d_{\mathrm{ORB}} / 50)$, and a candidate is accepted if $\rho_k \geq \tau_{\mathrm{LC}} = 0.75$.

\subsubsection{Temporal consistency gate.}
A single high-scoring frame pair can arise from a textureless region or a repeated pattern~\cite{milford2012seqslam,lowry2016visual}. The system therefore confirms a loop closure only after $\kappa = 3$ \emph{consecutive} frames in which the same candidate $v_k$ achieves $\rho_k \geq \tau_{\mathrm{LC}}$, eliminating single-frame false positives without requiring full sequence descriptors.

\subsubsection{Anchored Gauss-Seidel relaxation.}

Upon loop-closure confirmation, a zero-motion constraint is inserted between the current node $v_{k^\star}$ and the matched node $v_{k_{\mathrm{match}}}$. The pose graph is then refined using damped Gauss-Seidel relaxation over all forward edges ($k<l$), applying equal half-corrections to both endpoints:
\begin{align}
\boldsymbol\varepsilon_{kl}
&= (x_k + \Delta x_{kl} - x_l,\; y_k + \Delta y_{kl} - y_l),
\label{eq:err_x} \\[2pt]
x_k &\leftarrow x_k - \tfrac{\alpha_g}{2} w_{kl} \varepsilon^x_{kl}, \quad
x_l \leftarrow x_l + \tfrac{\alpha_g}{2} w_{kl} \varepsilon^x_{kl},
\label{eq:relax}
\end{align}
and analogously for $y$ and $\theta$. Here $\alpha_g=0.5$ and $w_{kl}\in[0,1]$ denotes the Hebbian edge strength (initially $0.5$). Relaxation runs for up to 150 iterations and terminates early if
$\max_{kl}\|\boldsymbol\varepsilon_{kl}\|_2 < 10^{-3}$\,m. The matched node $v_{k_{\mathrm{match}}}$ is held fixed during optimization and restored afterward, acting as an anchor for the recognized landmark.

Equal half-corrections distribute accumulated odometric error symmetrically across the trajectory, preserving the centroid of the node set. This differs from asymmetric updates used in RatSLAM~\cite{milford2004ratslam}, where corrections are applied to a single endpoint, causing the map centroid to drift toward the loop-closure anchor.

% \begin{proposition}[Centroid-preserving relaxation]
% At each iteration of Eq.~\ref{eq:relax}, the centroid
% $\bar{\mathbf{p}}=\tfrac{1}{|\mathcal{V}|}\sum_k (x_k,y_k)$
% remains invariant when the anchor node is excluded, since each non-anchor edge applies equal and opposite corrections to its endpoints.
% \end{proposition}

% \subsubsection{Post-closure state correction.}
% \begin{figure*}[ht!]
%     \centering
%     \includegraphics[width=0.68\linewidth]{figures/Fig4_2.pdf}
%     \caption{Qualitative trajectory reconstruction across five navigation sequences. For each sequence, the top panel shows the simulator ground-truth trajectory and the bottom panel shows the cognitive map reconstructed by the proposed system. 
%     The green circle denotes the start position and the red square denotes the end position. Although the map is constructed in an internal coordinate frame using optic-flow-based path integration, the reconstructed trajectories preserve the overall topology of the environments and reflect successful loop-closure corrections.}
%     \label{fig:trajectory_results}
% \end{figure*}

% \begin{figure*}[ht!]
%     \centering
%     \includegraphics[width=0.64\linewidth]{figures/ratslam_compare.png}
%     \caption{Comparison of trajectories between ground truth, \paperName, and RatSLAM \cite{milford2004ratslam} on two sequences. The green circle indicates the start position and the red square indicates the end position. The number of detected places is shown for each method.}
%     \label{fig:compare_ratslam}
% \end{figure*}

\begin{figure}[ht!]
\centering
\includegraphics[width=0.4\textwidth]{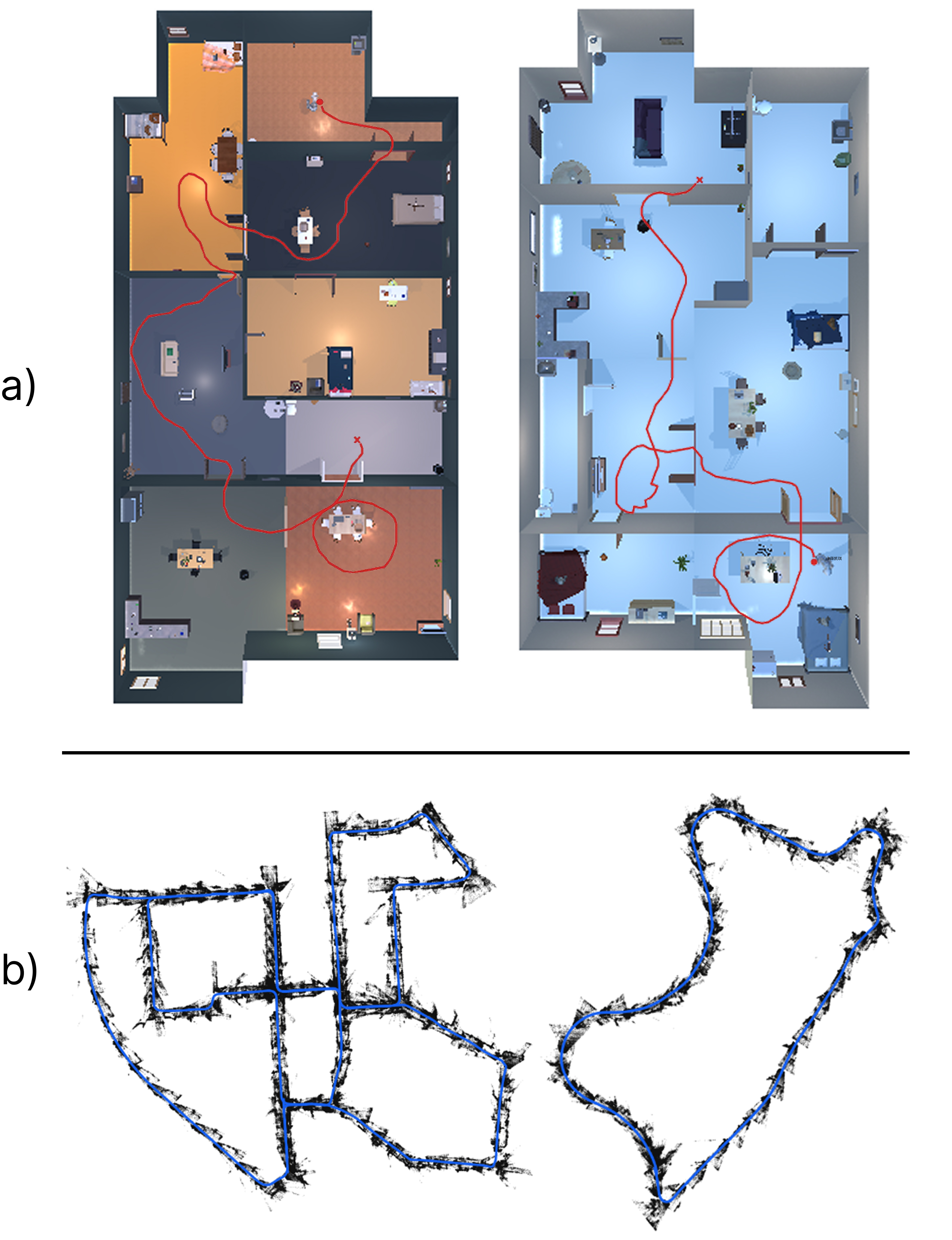}
\caption{Overview of the two datasets used for evaluation.
(a) Top-down views of two AI2-THOR indoor scenes with the agent's
exploration trajectory overlaid in red.
(b) Trajectory graphs from the KITTI outdoor benchmark.}

\label{fig:data1}
\end{figure}

\begin{figure}[ht!]
    \centering
    \includegraphics[width=0.45\textwidth]{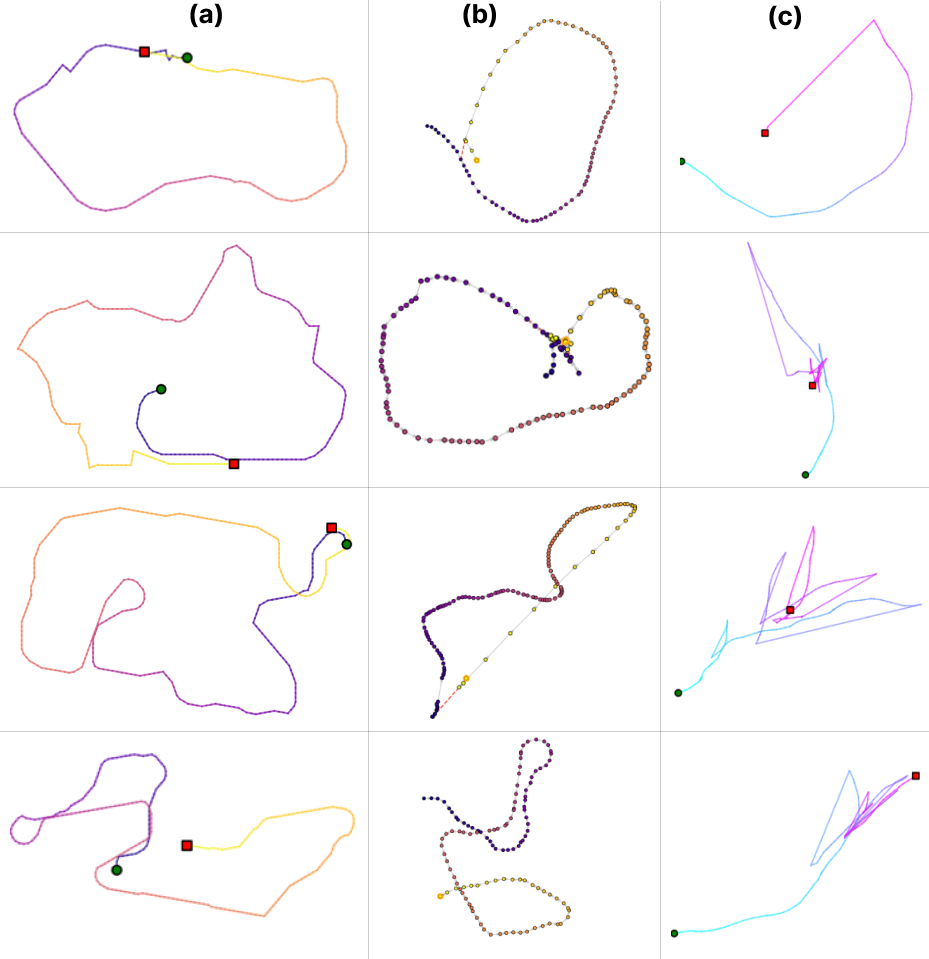}
    \caption{Comparison of trajectories between (a) Ground Truth, (b) \paperName, and (c) RatSLAM \cite{milford2004ratslam} on four sequences. The green circle indicates the start position, and the red square indicates the end position. The number of detected places is shown for each method.}
    \label{fig:compare_ratslam}
\end{figure}

After relaxation, the headings of the current and matched nodes are aligned with the stored frame heading:
\begin{equation}
\theta_{k^\star} \leftarrow \theta^{\mathrm{frame}}_{k_{\mathrm{match}}},
\quad
\theta_{k_{\mathrm{match}}} \leftarrow \theta^{\mathrm{frame}}_{k_{\mathrm{match}}}.
\label{eq:lc_heading_fix}
\end{equation}

The head-direction population is then injected with a Gaussian bump at this heading, and the grid-cell CAN is corrected via backprojection from place cells. The path integrator coordinates are finally snapped to the relaxed position of $v_{k^\star}$.

After the coordinate snap, the PI motion history is cleared to remove stale velocity estimates, while the frame buffer \texttt{prev\_frame} is retained. This ensures that the next odometry update uses the pair $(\mathbf{I}_t,\mathbf{I}_{t+1})$, for a single physical step.

\section{Experiments}
\subsection{Implementation Settings} \label{sec:impl}
All parameters are either derived from biological measurements or set via a one-time scale analysis. $\lambda_v{=}0.10$, $s_{\max}{=}140$\,px, and $\alpha_\theta{=}100^\circ$~\cite{milford2004ratslam}. Visual place cells use $\tau_s{=}0.97$, $\tau_d{=}0.10$\,m, and $\tau_m{=}0.05$\,m. Boundary cells use $N_{\mathrm{rays}}{=}32$ directions, IIR coefficient $\alpha_b{=}0.6$, and edge threshold $\tau_e{=}40$. The HD ring attractor uses $N_{\mathrm{HD}}{=}60$ neurons~\cite{skaggs1995model}, Mexican-hat amplitudes $A_{\mathrm{exc}}{=}1.0$ and $A_{\mathrm{inh}}{=}0.35$, AHV phase offset $\delta{=}\pi/12$, external learning rate $\eta_{\mathrm{ext}}{=}0.1$, and recurrent step $\eta_{\mathrm{rec}}{=}0.3$~\cite{zhang1996representation}; the boundary-cue gain is $\gamma_b{=}0.3$ and target firing rate $r_0{=}0.1$. Loop closure uses score threshold $\tau_{\mathrm{LC}}{=}0.75$, temporal gate $\kappa{=}3$~\cite{milford2012seqslam}, correction factor $\alpha_g{=}0.50$, minimum candidate distance $d_{\min}{=}0.05$\,m, minimum candidate age $15$ frames, and minimum map size $|\mathcal{V}| \geq 4$, pose fusion uses $\alpha_0{=}0.65$ and grid-cell blend cap $\beta_{\mathrm{gc,max}}{=}0.50$.

We evaluate \paperName{} on two datasets: AI2-THOR~\cite{kolve2017ai2thor} using ProcTHOR-10K~\cite{deitke2022procthor}, and the KITTI Odometry dataset~\cite{Geiger2012AreWR}. For AI2-THOR, we select ten indoor scenes and collect RGB trajectories at a resolution of $640{\times}480$, with the agent height fixed at 0.9\,m. The agent follows discrete actions consisting of 0.1\,m forward movements and $\pm20^\circ$ rotations, yielding 12 ground-truth loop closures for evaluation. For KITTI, we evaluate four odometry sequences using the same parameters without modification. Figure~\ref{fig:data1} shows representative scenes from both datasets.

% \subsection{Quantitative Results}
\subsection{Experiment Results}
% \subsection{Qualitative Results}
\subsubsection{Evaluation on AI2-THOR}
\label{sec:exp_ai2thor}

\begin{figure}[ht!]
\centering
\includegraphics[width=0.49\textwidth]{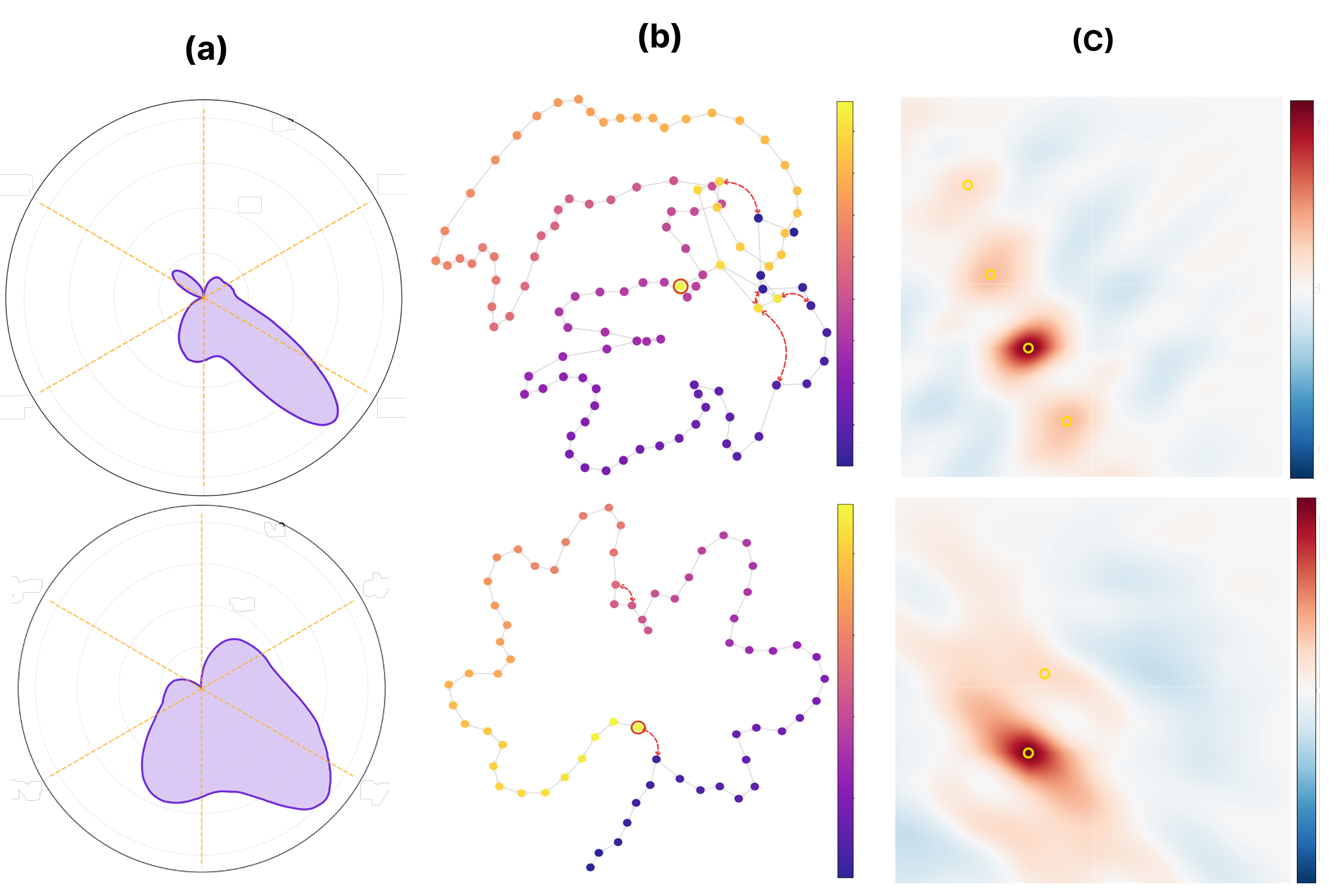}
\caption{Spatial representation analysis of \paperName. (a) Memory graph of place experiences where nodes are colored by creation frame and dashed edges indicate loop closures. (b) Two-dimensional spatial autocorrelogram computed using Pearson correlation. (c) The angular spectrum for estimating the grid score.}
\label{fig:analysis}
\end{figure}

% \begin{figure}[ht!]
% \centering
% \includegraphics[width=0.4\textwidth]{figures/Group 89.jpg}
% \caption{Overview of the two datasets used for evaluation.
% (a) Top-down views of two AI2-THOR indoor scenes with the agent's
% exploration trajectory overlaid in red.
% (b) Trajectory graphs from the KITTI outdoor benchmark.}

% \label{fig:data1}
% \end{figure}

Figure~\ref{fig:compare_ratslam} compares four sequences. \paperName~retains recognizable loop-like structures, whereas several RatSLAM trajectories exhibit stretching or collapse. However, \paperName~also shows substantial distortion, particularly in the third row. Without common alignment or scale bars, these plots support qualitative comparison only, not lower metric error or differences in place counts. We therefore evaluate loop-event detection rather than metric trajectory accuracy.

\begin{reminder}
The proposed system constructs a topological cognitive map in an arbitrary coordinate frame without metric optimization, direct comparison with conventional metric SLAM systems is not appropriate.    
\end{reminder}

Figure~\ref{fig:analysis} illustrates the spatial representations generated by \paperName. In Fig.~\ref{fig:analysis}(a), nodes represent stored place experiences, colored by creation frame; solid edges denote sequential transitions, while dashed links indicate loop closures. The resulting graph associates temporally distant observations from revisited locations. Figure~\ref{fig:analysis}(b) shows a two-dimensional spatial autocorrelogram computed using Pearson correlation across spatial offsets, with a strong central peak and decreasing correlation at larger displacements, indicating similar representations for nearby locations. The angular power spectrum in Fig.~\ref{fig:analysis}(c) shows a dominant orientation near $120^\circ$ across experiments.

We quantitatively evaluate loop-closure detection against RatSLAM~\cite{milford2004ratslam} and NeuroSLAM~\cite{Yu2019NeuroSLAMAB} using 12 ground-truth loop-closure events across the scenes. Table~\ref{tab:loop_detection} reports the number of loop detections (NCL), true positives (TP), false positives (FP), precision (P), and recall (R). A detection is considered a true positive if it overlaps a ground-truth event in at least one frame.

\begin{table}[!ht]
\centering
\caption{Quantitative loop-closure evaluation on AI2-THOR scenes.
GT Loops = ground-truth loop-closure events. NCL = number of closed
loops detected (NCL = TP + FP). A detection is a true positive if it
overlaps a GT event in at least one frame. Precision (P) and Recall
(R) are reported as decimal values.}
\label{tab:loop_detection}
\small
\resizebox{\linewidth}{!}{%
\begin{tabular}{lcccccc}
\hline
Method & GT Loops & NCL & TP & FP & P & R \\
\hline
RatSLAM~\cite{milford2004ratslam} & 12 & 11 & 8  & 3 & 0.73 & 0.67 \\
NeuroSLAM~\cite{Yu2019NeuroSLAMAB} & 12 & 12 & 9  & 3 & 0.75 & 0.75 \\
\paperName~(Ours)                  & 12 & 12 & 10 & 2 & 0.83 & 0.83 \\
\hline
\end{tabular}
}
\end{table}
\paperName~detects 10 of the 12 ground-truth loop closures, achieving an LDR of 83.33\%, compared with 66.67\% for RatSLAM.

\subsubsection{Evaluation on KITTI}
\label{sec:exp_kitti}

We further evaluate \paperName{} on the KITTI Odometry dataset.
Ground-truth loop closures are derived from the KITTI ground-truth
poses using the following criteria: a pair of frames $(i,j)$ is
considered a loop closure if the frames are separated by at least
100 frames, the traveled distance between them is at least 20\,m,
and their spatial distance is within a radius of 5\,m. Consecutive
frame pairs satisfying these criteria are grouped into loop events,
where a loop event is a maximal set of frames revisiting the same
place. Under these criteria, the evaluation contains 4, 3, 3, and 1
ground-truth loop events for sequences 00, 05, 08, and 09,
respectively. Sequence 01 is a highway scenario with no significant
revisits and is therefore excluded. Table~\ref{tab:kitti_results}
reports the detection performance, where NCL denotes the number of
closed loops detected by \paperName{}.

\begin{table}[!ht]
\centering
\caption{Loop-closure evaluation on KITTI sequences at the event level.
GT Loops = ground-truth loop events. NCL = Number of Closed Loops
detected by \paperName. A detection is a true positive if it overlaps
a GT event in at least one frame.}
\label{tab:kitti_results}
\small
\resizebox{\linewidth}{!}{
\begin{tabular}{lcccccc}
\hline
Sequence & GT Loops & NCL & TP & FP & P & R \\
\hline
00 (Urban)          & 4 & 10 & 4 & 6 & 0.40 & 1.00 \\
05 (Urban)          & 3 & 11 & 3 & 8 & 0.27 & 1.00 \\
08 (Urban)          & 3 &  9 & 3 & 6 & 0.33 & 1.00 \\
09 (Country+Urban)  & 1 &  1 & 1 & 0 & 1.00 & 1.00 \\
\hline
\textbf{Avg}        & \textbf{2.75} & \textbf{7.75} & -- & -- & \textbf{0.50} & \textbf{1.00} \\
\hline
\end{tabular}
}
\end{table}

\paperName{} achieves perfect recall (1.00) on all four KITTI sequences. Every ground-truth loop event is detected, while the average precision is 0.50. The moderate precision reflects the topological nature of the hippocampal memory, which may identify visually similar locations as candidate loops. These false positives are subsequently filtered by the geometric verification stage. Reducing false positives through tighter visual verification is left for future work.

\subsection{Ablation Study}

We conduct the ablation study on the AI2-THOR evaluation set using the same 12 ground-truth loop-closure events. Each variant removes one component while keeping the other settings unchanged. As shown in Table~\ref{tab:ablation}, the full system achieves a recall of 83.33\%. Removing the heading-confidence gate reduces recall to 66.67\%, while removing visual place cells causes the largest drop to 16.67\%. Removing boundary or grid cells results in a smaller reduction to 75.00\%.

\begin{table}[!ht]
\centering
\caption{Ablation study of the proposed components on the AI2-THOR evaluation set.}
\label{tab:ablation}
\small
\begin{tabular}{lc}
\hline
\textbf{Configuration} & \textbf{Recall (\%) $\uparrow$} \\
\hline
w/o Heading-Confidence Gate & 66.67 \\
w/o Visual Place Cells & 16.67 \\
w/o Boundary Cells & 75.00 \\
w/o Grid Cells & 75.00 \\
\hline
\textbf{\paperName} & \textbf{83.33} \\
\hline
\end{tabular}
\end{table}
\section{Conclusion}
\paperName~integrates hippocampal-inspired spatial representations for monocular cognitive mapping without offline training or auxiliary sensors. Indoor comparisons and ablations support its loop-detection capability, while KITTI results reveal persistent false positives despite detecting all evaluated GT events. The evidence supports qualitative topology and loop detection, not metric accuracy or controlled appearance robustness. Future work will strengthen loop verification, evaluate larger environments, and quantify map consistency and parameter sensitivity.

% \begin{figure*}
%     \centering
%     \includegraphics[width=1\linewidth]{Group 93.pdf}
%     \caption{Enter Caption}
%     \label{fig:placeholder}
% \end{figure*}

\bibliographystyle{IEEEtran}
\bibliography{IEEEabrv, 09_references}

\begin{thebibliography}{10}
\providecommand{\url}[1]{#1}
\csname url@rmstyle\endcsname
\providecommand{\newblock}{\relax}
\providecommand{\bibinfo}[2]{#2}
\providecommand\BIBentrySTDinterwordspacing{\spaceskip=0pt\relax}
\providecommand\BIBentryALTinterwordstretchfactor{4}
\providecommand\BIBentryALTinterwordspacing{\spaceskip=\fontdimen2\font plus
\BIBentryALTinterwordstretchfactor\fontdimen3\font minus \fontdimen4\font\relax}
\providecommand\BIBforeignlanguage[2]{{%
\expandafter\ifx\csname l@#1\endcsname\relax
\typeout{** WARNING: IEEEtran.bst: No hyphenation pattern has been}%
\typeout{** loaded for the language `#1'. Using the pattern for}%
\typeout{** the default language instead.}%
\else
\language=\csname l@#1\endcsname
\fi
#2}}

\bibitem{mur2015orb}
R.~Mur-Artal, J.~M.~M. Montiel, and J.~D. Tard{\'o}s, ``{ORB-SLAM}: A versatile and accurate monocular {SLAM} system,'' \emph{IEEE Transactions on Robotics}, vol.~31, no.~5, pp. 1147--1163, 2015.

\bibitem{campos2021orb}
C.~Campos, R.~Elvira, J.~J.~G. Rodr{\'i}guez, J.~M.~M. Montiel, and J.~D. Tard{\'o}s, ``{ORB-SLAM3}: An accurate open-source library for visual, visual--inertial, and multimap {SLAM},'' \emph{IEEE Transactions on Robotics}, vol.~37, no.~6, pp. 1874--1890, 2021.

\bibitem{arandjelovic2016netvlad}
R.~Arandjelovi{\'c}, P.~Gronat, A.~Torii, T.~Pajdla, and J.~Sivic, ``{NetVLAD}: {CNN} architecture for weakly supervised place recognition,'' in \emph{Proceedings of the IEEE Conference on Computer Vision and Pattern Recognition (CVPR)}, 2016, pp. 5297--5307.

\bibitem{milford2004ratslam}
M.~J. Milford, G.~F. Wyeth, and D.~Prasser, ``{RatSLAM}: A hippocampal model for simultaneous localization and mapping,'' in \emph{Proceedings of the IEEE International Conference on Robotics and Automation (ICRA)}, 2004, pp. 403--408.

\bibitem{milford2008mapping}
M.~J. Milford and G.~F. Wyeth, ``Mapping a suburb with a single camera using a biologically inspired {SLAM} system,'' \emph{IEEE Transactions on Robotics}, vol.~24, no.~5, pp. 1038--1053, 2008.

\bibitem{rublee2011orb}
E.~Rublee, V.~Rabaud, K.~Konolige, and G.~Bradski, ``{ORB}: An efficient alternative to {SIFT} or {SURF},'' in \emph{Proceedings of the IEEE International Conference on Computer Vision (ICCV)}, 2011, pp. 2564--2571.

\bibitem{galvez2012bags}
D.~G{\'a}lvez-L{\'o}pez and J.~D. Tard{\'o}s, ``Bags of binary words for fast place recognition in image sequences,'' \emph{IEEE Transactions on Robotics}, vol.~28, no.~5, pp. 1188--1197, 2012.

\bibitem{engel2018dso}
J.~Engel, V.~Koltun, and D.~Cremers, ``Direct sparse odometry,'' \emph{IEEE Transactions on Pattern Analysis and Machine Intelligence}, vol.~40, no.~3, pp. 611--625, 2018.

\bibitem{detone2018superpoint}
D.~DeTone, T.~Malisiewicz, and A.~Rabinovich, ``{SuperPoint}: Self-supervised interest point detection and description,'' in \emph{Proceedings of the IEEE/CVF Conference on Computer Vision and Pattern Recognition Workshops (CVPRW), Deep Learning for Visual SLAM Workshop}, 2018.

\bibitem{sarlin2020superglue}
P.-E. Sarlin, D.~DeTone, T.~Malisiewicz, and A.~Rabinovich, ``{SuperGlue}: Learning feature matching with graph neural networks,'' in \emph{Proceedings of the IEEE/CVF Conference on Computer Vision and Pattern Recognition (CVPR)}, 2020, pp. 4938--4947.

\bibitem{teed2021droid}
Z.~Teed and J.~Deng, ``Droid-slam: deep visual slam for monocular, stereo, and rgb-d cameras,'' in \emph{Proceedings of the 35th International Conference on Neural Information Processing Systems}, ser. NIPS '21.\hskip 1em plus 0.5em minus 0.4em\relax Red Hook, NY, USA: Curran Associates Inc., 2021.

\bibitem{Gao2023LandmarkTDA}
G.~Gao, Z.~Xiong, Y.~Zhao, and L.~Zhang, ``Landmark topology descriptor-based place recognition and localization under large view-point changes,'' \emph{Sensors (Basel, Switzerland)}, vol.~23, 2023.

\bibitem{pham2026t2nav}
D.~Pham, M.-A. Nguyen, T.~Doan, T.~Dang, \emph{et~al.}, ``T2nav algebraic topology aware temporal graph memory and loop detection for zeroshot visual navigation,'' \emph{arXiv preprint arXiv:2603.06918}, 2026.

\bibitem{360st_mapping}
H.~Liu, H.~Huang, S.-K. Yeung, and M.~Liu, ``360st-mapping: An online semantics-guided topological mapping module for omnidirectional visual slam,'' in \emph{2022 IEEE/RSJ International Conference on Intelligent Robots and Systems (IROS)}, 2022, pp. 802--807.

\bibitem{Suomela2023PlaceNavTNA}
L.~Suomela, J.~Kalliola, H.~Edelman, and J.-K. K{\"a}m{\"a}r{\"a}inen, ``Placenav: Topological navigation through place recognition,'' \emph{2024 IEEE International Conference on Robotics and Automation (ICRA)}, pp. 5205--5213, 2023.

\bibitem{navtopo}
K.~Muravyev and K.~Yakovlev, ``Navtopo: Leveraging topological maps for autonomous navigation of a mobile robot,'' in \emph{Interactive Collaborative Robotics: 9th International Conference, ICR 2024, Mexico City, Mexico, October 14–18, 2024, Proceedings}.\hskip 1em plus 0.5em minus 0.4em\relax Berlin, Heidelberg: Springer-Verlag, 2024, p. 144–157.

\bibitem{Yu2019NeuroSLAMAB}
\BIBentryALTinterwordspacing
F.~Yu, J.~Shang, Y.~Hu, and M.~Milford, ``Neuroslam: a brain-inspired slam system for 3d environments,'' \emph{Biological Cybernetics}, vol. 113, pp. 515 -- 545, 2019. [Online]. Available: \url{https://api.semanticscholar.org/CorpusID:203593009}
\BIBentrySTDinterwordspacing

\bibitem{arleo2000spatial}
A.~Arleo and W.~Gerstner, ``Spatial cognition and neuro-mimetic navigation: A model of hippocampal place cell activity,'' \emph{Biological Cybernetics}, vol.~83, no.~3, pp. 287--299, 2000.

\bibitem{strosslin2005robust}
T.~Strosslin, D.~Sheynikhovich, R.~Chavarriaga, and W.~Gerstner, ``Robust self-localisation and navigation based on hippocampal place cells,'' in \emph{Proceedings of the IEEE/RSJ International Conference on Intelligent Robots and Systems (IROS)}, 2005, pp. 3785--3792.

\bibitem{burak2009accurate}
Y.~Burak and I.~R. Fiete, ``Accurate path integration in continuous attractor network models of grid cells,'' \emph{PLOS Computational Biology}, vol.~5, no.~2, p. e1000291, 2009.

\bibitem{skaggs1995model}
W.~E. Skaggs, J.~J. Knierim, H.~S. Kudrimoti, and B.~L. McNaughton, ``A model of the neural basis of the rat's sense of direction,'' \emph{Advances in Neural Information Processing Systems}, vol.~7, pp. 173--180, 1995.

\bibitem{zhang1996representation}
K.~Zhang, ``Representation of spatial orientation by the intrinsic dynamics of the head-direction cell ensemble: A theory,'' \emph{Journal of Neuroscience}, vol.~16, no.~6, pp. 2112--2126, 1996.

\bibitem{Novo2024NeuromorphicPAA}
{\'A}.~Novo, F.~Lobon, H.~G. de~Marina, S.~Romero, and F.~Barranco, ``Neuromorphic perception and navigation for mobile robots: A review,'' \emph{ACM Computing Surveys}, vol.~56, pp. 1 -- 37, 2024.

\bibitem{Firoozi2023FoundationMIA}
R.~Firoozi, J.~Tucker, S.~Tian, A.~Majumdar, J.~Sun, W.~Liu, Y.~Zhu, S.~Song, A.~Kapoor, K.~Hausman, B.~Ichter, D.~Driess, J.~Wu, C.~Lu, and M.~Schwager, ``Foundation models in robotics: Applications, challenges, and the future,'' \emph{The International Journal of Robotics Research}, vol.~44, pp. 701 -- 739, 2023.

\bibitem{Zhou2023NavGPTERA}
G.~Zhou, Y.~Hong, and Q.~Wu, ``Navgpt: Explicit reasoning in vision-and-language navigation with large language models,'' in \emph{AAAI Conference on Artificial Intelligence}, 2023.

\bibitem{shah2023vint}
D.~Shah, A.~Sridhar, N.~Dashora, K.~Stachowicz, K.~Black, N.~Hirose, and S.~Levine, ``Vi{NT}: A foundation model for visual navigation,'' in \emph{7th Annual Conference on Robot Learning}, 2023.

\bibitem{epstein2017cognitive}
R.~A. Epstein, E.~Z. Patai, J.~B. Julian, and H.~J. Spiers, ``The cognitive map in humans: Spatial navigation and beyond,'' \emph{Nature Neuroscience}, vol.~20, no.~11, pp. 1504--1513, 2017.

\bibitem{moser2008place}
E.~I. Moser, E.~Kropff, and M.-B. Moser, ``Place cells, grid cells, and the brain's spatial representation system,'' \emph{Annual Review of Neuroscience}, vol.~31, pp. 69--89, 2008.

\bibitem{okeefe1978hippocampus}
J.~O'Keefe and L.~Nadel, \emph{The Hippocampus as a Cognitive Map}.\hskip 1em plus 0.5em minus 0.4em\relax Oxford, UK: Oxford University Press, 1978.

\bibitem{fernandez2022place}
J.~A. Fern{\'a}ndez-Le{\'o}n, G.~G. Acosta, G.~Tejera, M.~A. Ciampini, R.~Beccaria, G.~Sanchez, and T.~N. {\'O}~Bhriain, ``Place cells correct grid cells at the boundary: The role of boundary vector cells in spatial learning and the geometric module,'' \emph{Scientific Reports}, vol.~12, no.~1, pp. 1--18, 2022.

\bibitem{hafting2005microstructure}
T.~Hafting, M.~Fyhn, S.~Molden, M.-B. Moser, and E.~I. Moser, ``Microstructure of a spatial map in the entorhinal cortex,'' \emph{Nature}, vol. 436, no. 7052, pp. 801--806, 2005.

\bibitem{okeefe1996geometric}
J.~O'Keefe and N.~Burgess, ``Geometric determinants of the place fields of hippocampal neurons,'' \emph{Nature}, vol. 381, no. 6581, pp. 425--428, 1996.

\bibitem{barry2006experience}
C.~Barry, C.~Lever, R.~Hayman, T.~Hartley, S.~Burton, J.~O'Keefe, K.~Jeffery, and N.~Burgess, ``The boundary vector cell model of place cell firing and spatial memory,'' \emph{Reviews in the Neurosciences}, vol.~17, no. 1--2, pp. 71--97, 2006.

\bibitem{solstad2008representation}
T.~Solstad, C.~N. Boccara, E.~Kropff, M.-B. Moser, and E.~I. Moser, ``Representation of geometric borders in the entorhinal cortex,'' \emph{Science}, vol. 322, no. 5909, pp. 1865--1868, 2008.

\bibitem{taube1990head}
J.~S. Taube, R.~U. Muller, and J.~B. Ranck, ``Head-direction cells recorded from the postsubiculum in freely moving rats. {I}. description and quantitative analysis,'' \emph{Journal of Neuroscience}, vol.~10, no.~2, pp. 420--435, 1990.

\bibitem{milford2012seqslam}
M.~J. Milford and G.~F. Wyeth, ``{SeqSLAM}: Visual route-based navigation for sunny summer days and stormy winter nights,'' in \emph{Proceedings of the IEEE International Conference on Robotics and Automation (ICRA)}, 2012, pp. 1643--1649.

\bibitem{lowry2016visual}
S.~Lowry, N.~S{\"u}nderhauf, P.~Newman, J.~J. Leonard, D.~Cox, P.~Corke, and M.~J. Milford, ``Visual place recognition: A survey,'' \emph{IEEE Transactions on Robotics}, vol.~32, no.~1, pp. 1--19, 2016.

\bibitem{kolve2017ai2thor}
E.~Kolve, R.~Mottaghi, W.~Han, E.~VanderBilt, L.~Weihs, A.~Herrasti, D.~Gordon, Y.~Zhu, A.~Gupta, and A.~Farhadi, ``{AI2-THOR}: An interactive {3D} environment for visual {AI},'' 2017.

\bibitem{deitke2022procthor}
M.~Deitke, E.~VanderBilt, A.~Herrasti, L.~Weihs, K.~Ehsani, J.~Salvador, W.~Han, E.~Kolve, A.~Kembhavi, and R.~Mottaghi, ``{ProcTHOR}: Large-scale embodied {AI} using procedural generation,'' in \emph{Advances in Neural Information Processing Systems (NeurIPS)}, vol.~35, 2022, pp. 5982--5994.

\bibitem{Geiger2012AreWR}
\BIBentryALTinterwordspacing
A.~Geiger, P.~Lenz, and R.~Urtasun, ``Are we ready for autonomous driving? the kitti vision benchmark suite,'' \emph{2012 IEEE Conference on Computer Vision and Pattern Recognition}, pp. 3354--3361, 2012. [Online]. Available: \url{https://api.semanticscholar.org/CorpusID:6724907}
\BIBentrySTDinterwordspacing

\end{thebibliography}

\end{document}